%% file: main.tex
\documentclass[10pt,twocolumn,letterpaper]{article}

\usepackage[pagenumbers]{cvpr}

\input{preamble}

\definecolor{cvprblue}{rgb}{0.21,0.49,0.74}
\usepackage[pagebackref,breaklinks,colorlinks,allcolors=cvprblue]{hyperref}

\title{Contextualized Hypotheses for Real-Time Online Video Anomaly Detection}

\author{%
Riccardo Benevelli\textsuperscript{1,2}\quad
Benedetta Liberatori\textsuperscript{1}\quad
Alberto Ancilotto\textsuperscript{2}\quad
Elisabetta Farella\textsuperscript{2}\quad\\[0.15em]
Elisa Ricci\textsuperscript{1,2}\quad
Lorenzo Vaquero\textsuperscript{2}\\[0.4em]
\textsuperscript{1}University of Trento\qquad
\textsuperscript{2}Fondazione Bruno Kessler\\[0.2em]
{\small\href{https://riccardobenevelli.com/chad}{\textbf{\texttt{riccardobenevelli.com/chad}}}}
}

\begin{document}
\maketitle
\input{fig/teaser}
\input{sections/0_abstract}
\input{sections/1_introduction}

\input{sections/2_related_work}

\input{sections/3_problem_formulation}
\input{sections/4_method}

\input{sections/5_experiments}

\input{sections/6-7}
\input{sections/6_ablations}
\input{sections/7_conclusions}

\pagebreak

\input{sections/Acknowledgements}

\input{sections/LLM_statement}

{
    \small
    \bibliographystyle{ieeenat_fullname}
    \bibliography{main}
}

\input{sections/8_supplementary}

\end{document}

%% file: preamble.tex
\usepackage{cuted}
\usepackage{currfile}
\usepackage{caption}

\usepackage[utf8]{inputenc}
\usepackage[T1]{fontenc}
\usepackage{url}
\usepackage{booktabs}
\usepackage{amsfonts}
\usepackage{nicefrac}
\usepackage{microtype}
\usepackage{xcolor}

\usepackage{multirow}
\usepackage{amssymb}
\usepackage[table]{xcolor}
\usepackage[dvipsnames]{xcolor}
\usepackage{tabularx}
\usepackage{graphicx}
\usepackage{caption}
\usepackage{makecell} 
\usepackage{fp}
\usepackage{xspace}
\usepackage{amsmath}
\usepackage[breakable,skins]{tcolorbox}
\usepackage{soul}
\usepackage{wrapfig}
\usepackage{pifont}
\usepackage{enumitem}
\usepackage{xcolor} 
\usepackage{graphicx}

\definecolor{ourcolor}{rgb}{0.98, 0.94, 1.0}
\definecolor{badgray}{HTML}{666666}

\definecolor{generatorcolor}{HTML}{0ADAFF}
\definecolor{bankcolor}{HTML}{E1C866}
\definecolor{retrievalcolor}{HTML}{F3712B}
\definecolor{normalhypcolor}{HTML}{05770F}
\definecolor{anomaloushypcolor}{HTML}{B11408}

\newcommand{\methodname}{\textsc{Chad}\xspace}
\newcommand{\methodnameacro}{\textbf{C}ontextualized \textbf{H}ypotheses for \textbf{A}nomaly \textbf{D}etection\xspace}

\usepackage{calc}

\newlength{\DepthReference}
\newlength{\HeightReference}
\newlength{\Width}%

\newcommand{\MyColorBox}[2][red]%
{%
    \settowidth{\Width}{#2}%
    \fcolorbox{#1}{white}%
    {%
        \raisebox{-\DepthReference}%
        {%
                \parbox[b][\HeightReference+\DepthReference][c]{\Width}{\centering\textcolor{#1}{#2}}%
        }%
    }%
}

\newtcolorbox{promptbox}[1]{
  title={#1},
  colback=gray!7,
  colframe=gray!45,
  colbacktitle=gray!45,
  coltitle=black,
  fonttitle=\bfseries\small,
  boxrule=0.6pt,
  arc=2pt,
  top=6pt, bottom=6pt, left=8pt, right=8pt,
  toptitle=3pt, bottomtitle=3pt,
}

\newcommand{\conditionalvspace}{%
  \par
  \ifdim\dimexpr\pagegoal-\pagetotal\relax<2\baselineskip
    \vspace*{-12pt}%
  \fi
}

%% file: fig/teaser.tex
\begin{strip}
\centering
\includegraphics[width=0.925\linewidth]{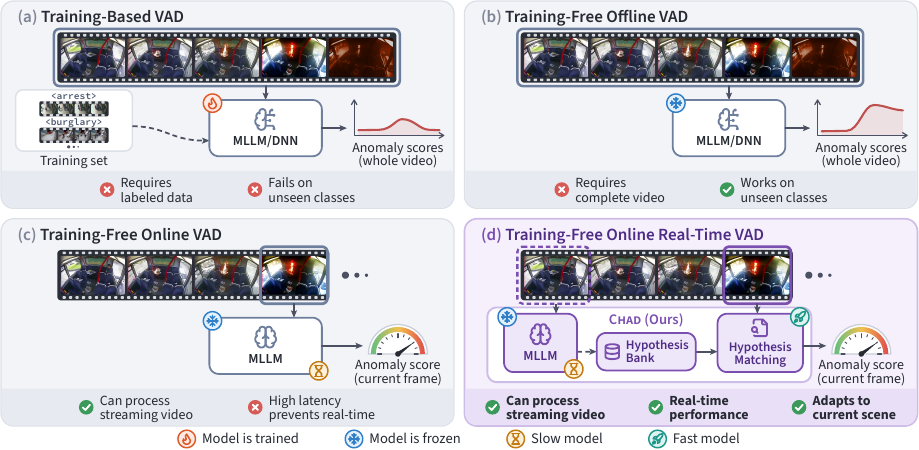}
\captionsetup{hypcap=false}
\captionof{figure}{\textbf{Settings for Video Anomaly Detection (VAD):}
\textbf{(a)} \emph{Training-based methods}~\cite{ye2025vera,cai2025hiprobe} require labeled data and learn a fixed anomaly vocabulary.
\textbf{(b)} \emph{Training-free offline}~\cite{zanella2024harnessing,lee2025flashback} methods generalize to unseen events but require the complete video before predicting a score.
\textbf{(c)} \emph{Training-free online methods}~\cite{yang2025monitor} process frames sequentially but remain too slow for real-time deployment.
\textbf{(d)} \emph{Our proposed \textbf{\methodname}} is the first training-free method to satisfy all three requirements: no task-specific training, online scoring, and real-time throughput.
}
\captionsetup{hypcap=true}
\label{fig:teaser}%
\end{strip}

%% file: sections/0_abstract.tex
\begin{abstract}
Video Anomaly Detection (VAD) in streaming settings must identify rare, open-ended, and scene-dependent events while operating online and at frame rate.
Training-based VAD methods assume fixed distributions and predefined anomaly categories, limiting generalization to unseen events.
In contrast, training-free approaches based on Multimodal Large Language Models (MLLMs) are more flexible but often rely on global temporal context or lack real-time throughput.
We propose \textbf{\methodname} (\methodnameacro), a \textit{training-free} VAD framework supporting \textit{online inference}, \textit{real-time throughput}, and scene-adaptive anomaly detection.
\methodname detects anomalies by matching frames against a per-video bank of \emph{contextualized hypotheses}: short textual conjectures describing plausible normal scene continuations and anomalous deviations grounded in them.
\methodname separates hypothesis formation from anomaly scoring into two asynchronous branches sharing a Hypothesis Bank.
A slow Hypothesis Generator periodically prompts a frozen MLLM on the latest frame to update the Hypothesis Bank with scene-grounded normal and anomalous hypotheses.
In parallel, a fast Evidence Matching branch encodes incoming frames with a frozen video encoder and matches them against the Hypothesis Bank to produce frame-level anomaly scores.
This design avoids future frames, temporal smoothing, and autoregressive computation in the decision branch.
Experiments on UCF-Crime and XD-Violence show that \methodname achieves state-of-the-art performance among online training-free methods while maintaining real-time inference, with an average end-to-end runtime of $13.4$\,ms per frame on a single RTX 3090.
\methodname also remains competitive with offline training-free approaches relying on future context or batch processing.
\end{abstract}

%% file: sections/1_introduction.tex
\section{Introduction}

Video anomaly detection (VAD) aims to temporally localize events that deviate from contextually normal behavior in a video.
Such events are rare, semantically diverse, and scene-dependent, making fixed category taxonomies insufficient to anticipate them in advance~\cite{wu2026deeplearning}.
In the streaming setting that motivates most real-world deployments, two additional constraints are fundamental.
First, inference must be \emph{online}: the anomaly score for a frame may depend only on past and present observations, never on future ones.
Second, inference must be \emph{real-time}: scores must be produced at the incoming stream rate.
For a typical $30$~fps video stream, this corresponds to an inter-frame budget of roughly $33$~ms per frame.
Together, these constraints define the online VAD setting studied in this work.

Training-based VAD methods (\cref{fig:teaser}(a)) achieve strong benchmark performance, but they bind the detector to the distribution and anomaly vocabulary observed during training.
As a result, changes in the deployment environment or in the set of events of interest typically require retraining or additional supervision~\cite{sultani2018real,hasan2016learning,liu2018future,zaheer2022generative}.
Recent training-free methods based on Vision Language Models (VLMs) and Multimodal Large Language Models (MLLMs) reduce this dependence on a fixed training taxonomy~\cite{zanella2024harnessing,lee2025flashback,yang2025monitor,shao2025eventvad,zou2026unlocking} (\cref{fig:teaser}(b)).
However, these training-free methods do not jointly address the online inference
and real-time throughput requirements of streaming VAD.

Flashback~\cite{lee2025flashback} replaces per-frame MLLM calls with similarity retrieval over a precomputed caption memory. However, it aggregates scores over overlapping windows that include future frames, preventing online operation.
Moreover, its memory is constructed offline, so its captions are fixed before the deployment scene is observed.
Conversely, MoniTor~\cite{yang2025monitor} preserves online processing by handling frames sequentially (\cref{fig:teaser}(c)), but routes each frame through five different captioners and an externally hosted LLM, incurring substantial computation and network-dependent latency that prevents real-time operation.

To address these limitations, we introduce \textbf{\methodname} (\methodnameacro), a training-free VAD framework based on an asynchronous dual-stream architecture that decouples hypothesis generation from anomaly scoring, as in \cref{fig:teaser}(d).
The slower \emph{Hypothesis Generator} branch periodically conditions a frozen MLLM on the most recent available frame to produce \emph{hypotheses}: short textual conjectures about how the observed scene may continue, both normal and anomalous.
These hypotheses are accumulated in a \emph{Hypothesis Bank}, which is updated as the scene evolves.
In parallel, the faster decision branch, \emph{Evidence Matching}, encodes the incoming video stream, weights the hypotheses of the Bank by their similarity to it, and aggregates their normal/anomalous labels into an anomaly score for each frame.
On UCF-Crime~\cite{sultani2018real} and XD-Violence~\cite{wu2020not}, \methodname achieves state-of-the-art performance among online training-free methods while remaining competitive with offline training-free approaches that rely on future context or batch processing.
Furthermore, \methodname is the only training-free online method to achieve real-time inference, with an end-to-end runtime of just $13.4$\,ms per frame on a single NVIDIA RTX 3090.

We summarize our contributions as follows:
\begin{itemize}
  \item We formalize online, real-time, training-free VAD through three requirements jointly unaddressed by prior work: causal scoring, sub-$33$~ms per-frame latency on commodity hardware, and no task-specific training.
  \item We propose \methodname, an asynchronous dual-stream framework that decouples generative hypothesis formation from anomaly scoring through a shared Hypothesis Bank.
  \item We introduce a contextualization mechanism that grounds anomaly types relevant to the observed scene in hypothesized normal continuations and uses $k$-means compression to maintain a fixed anomalous-to-normal ratio.

  \item \methodname achieves state-of-the-art performance among online training-free methods on UCF-Crime~\cite{sultani2018real} and XD-Violence~\cite{wu2020not}, demonstrating that real-time operation is compatible with strong detection accuracy.
\end{itemize}

%% file: sections/2_related_work.tex
\section{Related Work}

\noindent \textbf{Training-based VAD.}
Most VAD methods are trained on task-specific data and differ mainly in the labels they require.
Fully-supervised methods~\cite{landi2019anomaly,bai2019traffic} require frame-level labels, whose dense annotation is costly.
Weakly-supervised approaches, introduced by~\cite{sultani2018real} under a multiple-instance learning formulation, need only video-level labels and remain the dominant paradigm, recently improved by stronger temporal backbones~\cite{tian2021weakly,chen2023mgfn,li2022self,wu2022self} and CLIP-based representations~\cite{joo2023clip,wu2024vadclip,zanella2024delving}.
One-class methods~\cite{hasan2016learning,liu2018future,park2020learning} instead learn a model of normal activity and detect deviations from it, while unsupervised methods~\cite{zaheer2022generative,tur2023exploring,thakare2023dyannet} avoid labels altogether.
Some recent MLLM-based approaches~\cite{zhang2024holmes,ye2025vera,cai2025hiprobe} also follow this training-based paradigm.
Whatever the supervision, all these methods depend on data from the target task: a new camera setup, environment, or anomaly taxonomy typically requires collecting new data and retraining.
Our proposed \methodname, in contrast, operates without any task-specific training data.

\noindent \textbf{Training-free VAD.}
LAVAD~\cite{zanella2024harnessing} pioneered VAD without task-specific training data, converting frames into captions and using an LLM to summarize temporal windows and assign anomaly scores.
Follow-up methods largely retain this captioning-and-reasoning structure and change how visual evidence is organized or queried: event-aware segments replace fixed windows~\cite{shao2025eventvad,li2025vadtree}, ASK-Hint~\cite{zou2026unlocking} asks structured, action-centric questions grouped by anomaly class, and MCANet~\cite{dev2024mcanet} combines vision, audio, and language models.
All of them rely on autoregressive MLLM inference, which limits their suitability for low-latency streaming.

A second line of work removes autoregressive inference from scoring.
Flashback~\cite{lee2025flashback} builds offline a large fixed memory of captions and scores video segments by similarity retrieval against it, but this memory is scene-agnostic and costly to regenerate, and its noisy captions require offline score smoothing.
PRISM~\cite{chen2026prism} replaces this memory with a few semantic axes computed before deployment from a fixed pool of text descriptions, independently of the monitored scene.
NOVA~\cite{yin2026nova} similarly scores frames against a prompt bank built offline from an anomaly vocabulary, creating a normality anchor per video.
Alternatively, SphereVAD~\cite{huang2026spherevad} scores intermediate MLLM features by geodesic inference on the unit hypersphere, calibrated on synthetic images and on cross-video priors from the test set.
None of these methods updates its reference as the scene unfolds, and all of them smooth their scores over time.
Our proposed \methodname retains the efficiency of retrieval while making the memory dynamic: hypotheses are generated as the scene is observed, and each prediction requires a single cross-modal comparison with the bank, without temporal smoothing.

\noindent \textbf{Online VAD.} Online VAD targets streaming settings in which anomaly scores must be computed without access to future frames.
Real-time throughput is a further practical requirement, since delayed decisions reduce the utility of alerts.
Existing methods typically satisfy only part of these requirements.
Within the training-free paradigm, MoniTor~\cite{yang2025monitor} processes frames sequentially but relies on multiple captioning models and an externally hosted LLM (\ie, GLM-4-Flash~\cite{glm2024chatglm}), incurring high computational cost and latency.
Similarly, the online variant of LAVAD introduced in~\cite{yang2025monitor} removes the global score refinement of the original method~\cite{zanella2024harnessing} but still relies on frame-wise MLLM inference, resulting in lower accuracy and sub-real-time performance.
The online variant of the PANDA~\cite{yang2025panda} agentic framework has the same limitation: it reasons with an MLLM on each clip and leverages a hosted LLM and external tools, running below $1$\,fps.
To the best of our knowledge, \methodname is the first training-free VAD approach to achieve online and real-time inference while remaining scene-adaptive.

%% file: sections/3_problem_formulation.tex
\section{Problem Formulation}
\label{sec:problem_formulation}

Given an input video stream of frames $\mathcal{V} = \{I_t\}_{t \geq 1}$ with $I_t \in \mathbb{R}^{H \times W \times 3}$, a video anomaly detector is a function $f$ that, at each timestep $t$, produces a score $s_t \in [0, 1]$, with values near $0$ indicating normality and values near $1$ indicating anomalousness.
We require $f$ to satisfy three constraints.
First, $f$ is \emph{online}, \ie, $s_t = f(I_1, \dots, I_{t-1}, I_t)$ depends only on frames observed up to and including $t$, ruling out bidirectional modeling, temporal smoothing over future frames, and batch rescoring.

Second, $f$ is \emph{real-time}: it keeps pace with the input stream, with inference latency $\mathcal{L}(f)$, amortized per processed frame, satisfying $\mathcal{L}(f) \leq 1/30$~s on a commodity GPU.
Third, $f$ is \emph{training-free}: no parameter of any model is updated using video anomaly detection data, labeled or unlabeled, and no classifier is trained on pretrained features.
Together, these requirements define the setting of this work; in the following, we introduce \methodname, a method that jointly satisfies them.

%% file: sections/4_method.tex
\section{Method}
\label{sec:method}

\begin{figure*}[t]
\centering
\includegraphics[width=0.98\linewidth]{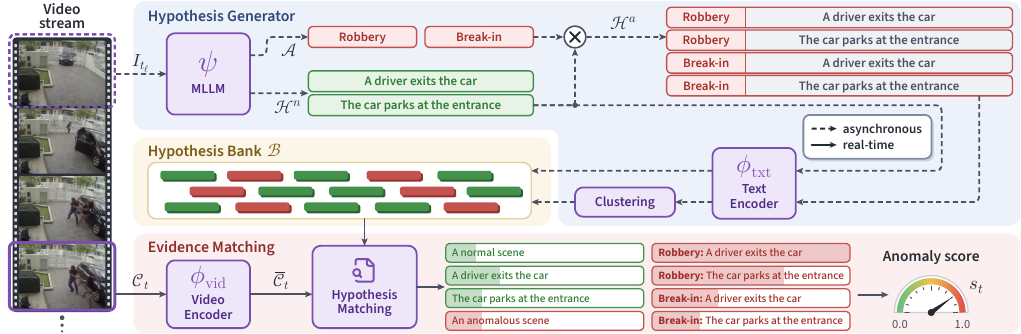}
\caption{%
\textbf{\methodname decouples hypothesis formation from anomaly scoring through a dual-stream architecture.}
A slower \emph{Hypothesis Generator} branch uses a frozen MLLM $\psi$ to generate \MyColorBox[normalhypcolor]{normal hypotheses} $\mathcal{H}^n$ and \MyColorBox[anomaloushypcolor]{anomaly types} $\mathcal{A}$, which are combined into scene-grounded anomalous hypotheses $\mathcal{H}^a$.
These hypotheses are iteratively added to the \emph{Hypothesis Bank} $\mathcal{B}$.
In parallel, a real-time \emph{Evidence Matching} branch encodes incoming frames and weights their similarity to the hypotheses in $\mathcal{B}$ to predict the anomaly score $s_t$.
}
\label{fig:architecture}
\end{figure*}

As shown in \cref{fig:architecture}, \methodname adopts a dual-stream design that decouples hypothesis formation from per-frame scoring.
Anomalies are detected by matching incoming video frames against a per-video set of textual hypotheses that grows dynamically to track the observed scene.
The \emph{Hypothesis Bank} (\cref{sec:bank}) stores these hypotheses as labelled embeddings, with normal entries describing plausible ordinary continuations of the scene and anomalous entries describing contextualized deviations from those continuations.
The \emph{Hypothesis Generator} (\cref{sec:generation}) populates the bank asynchronously, using a frozen MLLM to produce new hypotheses conditioned on the most recent available frame.
In parallel, a lightweight decision branch, \emph{Evidence Matching} (\cref{sec:retrieval}), scores incoming frames against the evolving state of the Hypothesis Bank.
By running the two streams asynchronously, \methodname isolates the high latency of MLLM-based generation from the low-latency decision branch, enabling real-time inference while allowing the Hypothesis Bank to adapt continuously to the observed scene.

\subsection{Hypothesis Bank}
\label{sec:bank}

Hypotheses are central to \methodname.
Unlike captions that describe observed events~\cite{zanella2024harnessing} or precomputed memories that encode fixed textual references~\cite{lee2025flashback}, each hypothesis $h$ is a scene-conditioned conjecture about what could plausibly unfold in $\mathcal{V}$ over a short future horizon.
\methodname maintains two types: \emph{normal hypotheses} $h^n$ describe a plausible ordinary continuation of the scene (\eg, ``\textit{the waiter approaches the customer}''), whereas \emph{anomalous hypotheses} $h^a$ describe an alternative continuation in which something abnormal happens instead (\eg, ``\textit{the waiter approaches the customer and starts a fight}'').
Together, these two types provide a textual reference against which incoming video evidence can be compared, casting anomaly detection as a matching problem rather than as autoregressive reasoning over each frame.
Generated from the current frame at inference time, hypotheses can describe events not visible in that frame, and the reference they form follows the scene as it evolves.

The Hypothesis Bank $\mathcal{B}$ is a per-video set of normal and anomalous hypotheses.
As shown in \cref{fig:architecture}, it stores each hypothesis together with its label (\ie, normal/anomalous) after mapping the textual conjecture into a shared cross-modal vision-language space.
Concretely, each entry in $\mathcal{B}$ is a pair $(\bar{h}, y)$, where $\bar{h} = \phi_{\mathrm{txt}}(h)$ is an $\ell_2$-normalised embedding produced by a frozen text encoder $\phi_{\mathrm{txt}}: \text{text} \to \mathbb{R}^D$, and $y \in \{0, 1\}$ indicates whether $h$ is normal ($y = 0$) or anomalous ($y = 1$).
This shared embedding space makes the bank usable for matching: Evidence Matching (\cref{sec:retrieval}) embeds video clips into the same space $\mathbb{R}^D$ and matches them against $\mathcal{B}$ via cosine similarity.

The Hypothesis Bank exists only for the duration of a single video.
At the start of each video, the bank $\mathcal{B}_0$ contains only two generic entries: ``\textit{A normal scene}'' and ``\textit{An anomalous scene}''.
As the video is processed, the Hypothesis Generator (\cref{sec:generation}) proposes additional normal and anomalous hypotheses, which are embedded and appended to $\mathcal{B}$.
The bank therefore grows dynamically over the course of the video.
On long streams, merging the closest older entries down to $400$ generated hypotheses bounds its size and changes AUC by at most $0.03$ points (\cref{sec:ablation}); all our results keep the unbounded bank.

\subsection{Hypothesis Generator}
\label{sec:generation}

The Hypothesis Generator runs asynchronously with respect to Evidence Matching, so that the latency of generation never delays the scoring of incoming frames (\cref{fig:architecture}, top; Appendix~\ref{app:async}).
It operates in generation cycles that start at regular intervals of video time (\cref{sec:experiments}): we denote the start time of cycle $\ell$ by $t_\ell$, with $t_1$ set to the beginning of the video stream.
At this time, the Hypothesis Generator reads the most recent available frame $I_{t_\ell} \in \mathcal{V}$ and produces a labelled set of hypothesis embeddings $\bar{\mathcal{H}}_\ell = \{(\bar{h}, y)\}$.
Unless otherwise stated, the remainder of this section describes an arbitrary generation cycle, with the cycle index $\ell$ omitted for readability.

\noindent\textbf{Normal Hypotheses $\bar{\mathcal{H}}^{n}$.}
Let $\psi$ denote a frozen MLLM that maps a frame-prompt pair $(I,P)$ to a textual response.
We first prompt $\psi$ to generate $N^n$ plausible ordinary continuations of the scene over a short future horizon, $\mathcal{H}^n = \psi(I, P_{\mathrm{norm}}) = \{h_i^n\}_{i=1}^{N^n}$.
Each hypothesis $h^n \in \mathcal{H}^n$ is then encoded with the text encoder $\phi_{\mathrm{txt}}$ and assigned the normal label $0$, yielding a set of normal hypothesis embeddings $\bar{\mathcal{H}}^n =
\{(\phi_{\mathrm{txt}}(h^n),\,0) \mid h^n \in \mathcal{H}^n\}$.
Beyond defining the normal reference for $\mathcal{V}$, the textual hypotheses in $\mathcal{H}^n$ also provide the contextual basis from which anomalous hypotheses are derived.

\noindent\textbf{Anomalous Hypotheses $\bar{\mathcal{H}}^{a}$.}
We prompt $\psi$ to obtain a set $\mathcal{A} = \{a_i\}_{i=1}^{|\mathcal{A}|}$ of anomaly types plausible in the scene (\eg, ``\textit{shoplifting}'' for a store), $\mathcal{A} = \psi(I, P_{\mathrm{anom}})$.
The number of anomaly types $|\mathcal{A}|$ is determined by $\psi$ and is therefore scene-dependent.
\methodname then contextualizes each $a_i \in \mathcal{A}$ within the normal continuations $\mathcal{H}^n$, without further calls to $\psi$.
To this end, we form the Cartesian product between the identified anomaly types $\mathcal{A}$ and the normal textual hypotheses $\mathcal{H}^n$.
Each pair $(a_i, h_j^n) \in \mathcal{A} \times \mathcal{H}^n$ is converted into a contextualized anomalous hypothesis through a structured text template $\Gamma$, yielding the textual anomalous set $\mathcal{H}^a = \bigl\{ \Gamma(a_i, h_j^n) \;\big|\; a_i \in \mathcal{A},\; h_j^n \in \mathcal{H}^n \bigr\}$,
where $|\mathcal{H}^a| = |\mathcal{A}| \cdot N^n$ and $\Gamma(a, h) = $ ``\textit{Anomalous scene:} [$a$]. [$h$]''.
Thus, anomalous hypotheses are not represented in isolation, but as a deviation from the current visual context and its expected continuation.

All anomalous hypotheses in $\mathcal{H}^a$ are encoded using the frozen text encoder $\phi_{\mathrm{txt}}$.
To keep the size of the local hypothesis set fixed across generation cycles, independently of the number of anomaly types returned by $\psi$, we cluster the candidate anomalous embeddings into exactly $N^a$ centroids using $k$-means: $\{\bar{h}^{a}_i\}_{i=1}^{N^a} = \mathrm{KMeans}(\phi_{\mathrm{txt}}(\mathcal{H}^a), N^a)$.
The resulting centroids summarize the diversity of the scene-conditioned anomalous candidates while enforcing a fixed anomalous-to-normal ratio of $N^a{:}N^n$ in every generation cycle, which also makes the matching cost predictable as the bank grows over time.
The labelled set of anomalous hypothesis embeddings is then $\bar{\mathcal{H}}^a = \{(\bar{h}^a_i,\,1)\}_{i=1}^{N^a}$.

\begin{table}[t]
\caption{%
\textbf{Comparison with state-of-the-art VAD methods} on XD-Violence~\cite{wu2020not} and UCF-Crime~\cite{sultani2018real} datasets. Shaded rows denote methods that are trained on labelled videos or access future frames.
}
\label{tab:main}
\input{tables/sota_comparison}
\end{table}

\noindent \textbf{Hypothesis Bank Update.}
At the end of a given generation cycle $\ell$, the Hypothesis Generator produces the set $\bar{\mathcal{H}}_\ell = \bar{\mathcal{H}}^n \cup \bar{\mathcal{H}}^a$, which is then used to update the Hypothesis Bank as $\mathcal{B}_\ell = \mathcal{B}_{\ell-1} \cup \bar{\mathcal{H}}_\ell$.
Until this update is complete, the Evidence Matching module continues to read from $\mathcal{B}_{\ell-1}$, so the decision branch is never interrupted.

\subsection{Evidence Matching}
\label{sec:retrieval}
Evidence Matching is the decision branch of \methodname, which \emph{scores frames in real time} (\cref{fig:architecture}, bottom).
It runs continuously at the video ingestion rate and, in accordance with the online constraint defined in \cref{sec:problem_formulation}, accesses only observations up to and including time $t$.
It assigns an anomaly score $s_t \in [0, 1]$ to frame $I_t$ by matching it against the hypotheses in the latest available snapshot of $\mathcal{B}$.

\noindent\textbf{Online frame encoding.}
Let $\phi_{\mathrm{vid}}: \mathbb{R}^{M \times H \times W \times 3} \to \mathbb{R}^D$ denote a frozen video encoder that maps a clip of $M$ frames to an $\ell_2$-normalised embedding in the shared multimodal space used by the text encoder $\phi_{\mathrm{txt}}$.
To score frame $I_t$, $\phi_{\mathrm{vid}}$ encodes it together with its $M-1$ preceding frames, $\mathcal{C}_t = (I_{t-M+1}, \ldots, I_t)$, yielding a unit-norm embedding $\bar{\mathcal{C}}_t = \phi_{\mathrm{vid}}(\mathcal{C}_t)$ used for evidence matching.

\noindent\textbf{Hypothesis matching.}
For every entry $(\bar{h}_i, y_i) \in \mathcal{B}$, we compute the cosine similarity $\sigma_i = \cos(\bar{\mathcal{C}}_t, \bar{h}_i)$ between the query embedding and the bank entry.
The anomaly score is then the sum of the hypothesis labels, each weighted by a softmax of these similarities:
\begin{equation}
    s_t = \sum_{i \in \mathcal{B}} w_i\, y_i,
    \qquad w_i = \frac{\exp(\sigma_i/\tau)}{\sum_{j \in \mathcal{B}} \exp(\sigma_j/\tau)},
    \label{eq:score}
\end{equation}
where temperature $\tau > 0$ sets how sharply the weight concentrates on the most similar hypotheses.
As $\mathcal{B}$ contains both normal and anomalous hypotheses, this score is high ($s_t \approx 1$) when the hypotheses most similar to the current clip are predominantly anomalous, and low ($s_t \approx 0$) when they are normal.
We apply no post-hoc smoothing or rescoring, preserving the online and lightweight nature of \methodname.

%% file: tables/sota_comparison.tex
\begin{minipage}[t]{\columnwidth}
\vspace{0pt}
\setlength\extrarowheight{-2pt}
\centering
\resizebox{0.99\linewidth}{!}{%
\begin{tabular}{@{}l@{\hskip 1pt}c | c@{\hskip 2pt}c@{\hskip 5pt}c@{}}
\toprule

\multicolumn{2}{@{}c|}{\multirow{2}{*}{\textbf{Method}}} & \multicolumn{2}{c}{\textbf{XD-Violence}} & \textbf{UCF-Crime} \\

 & & AUC (\%)$\uparrow$ & AP (\%)$\uparrow$ & AUC (\%)$\uparrow$  \\
 
\midrule
\midrule

\multicolumn{2}{l|}{\textsc{\textbf{Training-based}}} \\
\midrule

\rowcolor{gray!8} RTFM~\cite{tian2021weakly} & ICCV'21 & -- & 77.81 & 84.30 \\
\rowcolor{gray!8} MGFN~\cite{chen2023mgfn} & AAAI'23 & -- & 80.11 & 86.98 \\
\rowcolor{gray!8} CLIP-TSA~\cite{joo2023clip} & ICIP'23 & -- & 82.19 & 87.58 \\
\rowcolor{gray!8} VadCLIP~\cite{wu2024vadclip} & AAAI'24 & -- & 84.51 & 88.02  \\

\rowcolor{gray!8} Holmes-VAD~\cite{zhang2024holmes} & arXiv'24 & -- & 90.67 & 89.51 \\
\rowcolor{gray!8} HiProbe-VAD~\cite{cai2025hiprobe} & ACMMM'25 & -- & 82.15 & 86.72 \\
\rowcolor{gray!8} VERA~\cite{ye2025vera} & CVPR'25 & 88.26 & 70.54 & 86.55 \\

\midrule
\midrule

\multicolumn{2}{l|}{\textsc{\textbf{Training-Free Offline}}} \\
\midrule

\rowcolor{gray!8} LAVAD~\cite{zanella2024harnessing} & CVPR'24 & 85.36 & 62.01 & 80.28 \\
\rowcolor{gray!8} EventVAD~\cite{shao2025eventvad} & ACMMM'25 & 87.51 & 64.04 & 82.03 \\
\rowcolor{gray!8} Flashback~\cite{lee2025flashback} & arXiv'25 & 90.54 & 75.13 & 87.29 \\
\rowcolor{gray!8} ASK-Hint~\cite{zou2026unlocking} & WACV'26 & 90.31 & -- & 89.83 \\
\rowcolor{gray!8} SphereVAD~\cite{huang2026spherevad} & arXiv'26 & 95.74 & 86.99 & 86.38 \\
\rowcolor{gray!8} PRISM~\cite{chen2026prism} & ICML'26 & 93.42 & 77.48 & 88.85 \\
\rowcolor{gray!8} NOVA~\cite{yin2026nova} & arXiv'26 & 95.07 & 84.82 & 89.86 \\

\midrule
\midrule

\multicolumn{2}{l|}{\textsc{\textbf{Training-Free Online}}} \\
\midrule

LAVAD (online)~\cite{zanella2024harnessing} & CVPR'24 & 76.01 & 52.63 & 76.06 \\
MoniTor~\cite{yang2025monitor} & NeurIPS'25 & \underline{79.11} & 55.01 & \underline{82.57} \\
PANDA (online)~\cite{yang2025panda} & NeurIPS'25 & -- & \underline{63.57} & \underline{82.57} \\
\rowcolor{ourcolor} \textbf{\methodname~(Ours)} & -- & \textbf{92.45} & \textbf{80.04} & \textbf{84.45} \\
\bottomrule

\end{tabular}%
}
\end{minipage}

%% file: sections/5_experiments.tex
\begin{figure}[t]
\centering
\includegraphics[width=\linewidth]{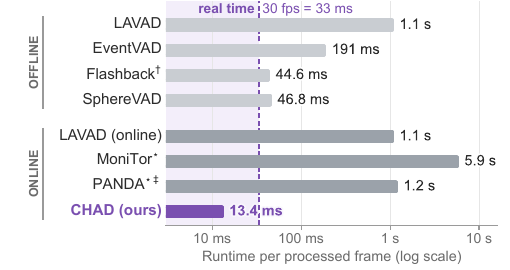}
\caption{%
\textbf{Average per-frame runtime of training-free VAD methods} on an NVIDIA RTX 3090.
$^\star$Part of the model relies on an externally hosted API.
$^\dagger$Reported by authors on an RTX\,3090. $^\ddagger$Reported by authors on an A6000.
}
\label{fig:runtime_comparison}
\end{figure}

\section{Experiments}
\label{sec:experiments}

\textbf{Datasets.} We evaluate \methodname on two standard large-scale VAD benchmarks.
\textbf{UCF-Crime}~\cite{sultani2018real} contains 1{,}900 surveillance videos covering 13 types of real-world anomalies.
Since \methodname is a training-free method, we only use the test split, which comprises 290 videos.
\textbf{XD-Violence}~\cite{wu2020not} contains 4{,}754 videos from movies and YouTube, covering 6 violence categories.
The test set contains 800 videos.

\noindent\textbf{Metrics.} Following prior work~\cite{zanella2024harnessing,ye2025vera,yang2025monitor}, we report the frame-level Area Under the ROC Curve (\textbf{AUC}) for both datasets and additionally report the frame-level Average Precision (\textbf{AP}) for XD-Violence.
Runtime is reported as average per-frame latency in milliseconds (\textbf{ms}), measured on a single NVIDIA RTX\,3090 on UCF-Crime videos, with the Hypothesis Generator and Evidence Matching running concurrently on the same GPU; a detailed latency comparison across platforms is provided in Appendix~\ref{app:latency}, and Appendix~\ref{app:delay} reports additional metrics~\cite{liu2025rethinking}.

\noindent\textbf{Implementation details.}
Unless otherwise stated, we use Qwen3-VL-Embedding-2B~\cite{li2026qwen3} as $\phi_{\mathrm{vid}}$ and $\phi_{\mathrm{txt}}$ and Qwen3-VL-8B-Instruct~\cite{qwen3vl} as $\psi$, with $N^n = N^a = 5$, $\tau = 0.1$, and $M = 8$.
Accuracy is evaluated with a generation cycle every $15$\,s of video (details in Appendix~\ref{app:config}).

\subsection{Comparison with State-of-the-Art}
\label{sec:sota}

We compare \methodname against state-of-the-art approaches, including \emph{training-based} methods~\cite{tian2021weakly,chen2023mgfn,joo2023clip,wu2024vadclip,zhang2024holmes,cai2025hiprobe,ye2025vera}, \emph{training-free offline} methods~\cite{zanella2024harnessing,shao2025eventvad,lee2025flashback,zou2026unlocking,huang2026spherevad,chen2026prism,yin2026nova}, and \emph{training-free online} methods~\cite{zanella2024harnessing,yang2025monitor,yang2025panda}.
Among these, \textbf{training-free online} methods constitute our primary point of comparison, as they share the online and training-free constraints, while we additionally target real-time throughput.

As shown in \cref{fig:runtime_comparison}, \methodname is the only training-free online method to achieve real-time inference, with an end-to-end runtime of $13.4$\,ms per frame on a single RTX\,3090, well below the $33$\,ms threshold for $30$ FPS.
Moreover, as reported in \cref{tab:main}, it achieves state-of-the-art results among training-free online methods: $92.45\%$ AUC and $80.04\%$ AP on XD-Violence, more than $13$ points above the best prior online results, and $84.45\%$ AUC on UCF-Crime, $1.88$ points above MoniTor and PANDA (online), while being about $440\times$ faster than MoniTor.
Notably, \methodname also compares favorably with training-free offline methods, despite their access to the entire video.
It outperforms LAVAD and EventVAD on all reported metrics, exceeds Flashback and ASK-Hint on XD-Violence, and delivers the fastest inference time among the training-free methods of \cref{fig:runtime_comparison}.

%% file: sections/6-7.tex
\noindent
\begin{figure}[t]
\centering
\includegraphics[width=0.98\linewidth]{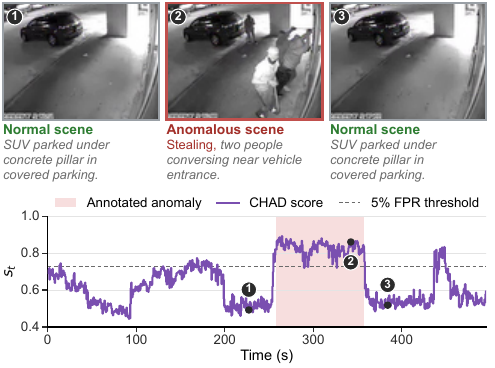}
\caption{%
\textbf{\methodname on \texttt{Burglary079} (UCF-Crime).} The shaded region marks the annotated anomaly. Below each keyframe, we report the predicted label and the best-matching hypothesis of that label: a normal hypothesis, or an anomaly type contextualized in a normal scene.
}
\label{fig:qual-burglary079}
\end{figure}

\noindent\textbf{Qualitative Results.}
\Cref{fig:qual-burglary079} shows the performance of \methodname in \texttt{Burglary079} (UCF-Crime), in which a group of people forces a gate next to a parked SUV.
While only the SUV is in view, the normal hypotheses describe it (``SUV parked under concrete pillar in covered parking''), and the predicted anomaly score $s_t$ stays below the threshold.
When the group approaches the gate, $s_t$ stays above the threshold for the whole annotated interval, with ``\textit{burglary}'' and ``\textit{stealing}'' hypotheses carrying most of the scoring mass.
Later, a person walks through the forced gate and drives the SUV away, causing $s_t$ to rise above the threshold again.
Additional qualitative examples are provided in Appendix~\ref{app:qualitative}.

%% file: sections/6_ablations.tex
\subsection{Ablation Study}
\label{sec:ablation}

We examine the key components of \methodname, focusing first
on scene-adaptive hypotheses, anomalous contextualization,
hypothesis balancing, and evidence aggregation.
We then investigate the efficiency and robustness of the
proposed design with respect to the number of hypotheses,
bank capacity, and choice of generative model.
Unless otherwise specified, all experiments use the
configuration of \cref{sec:experiments}.

\begin{table}[t]
\centering
\caption{%
\textbf{Effect of scene-adaptive hypotheses.}
We compare \methodname with its dynamic bank against a variant using $250{,}000$ static captions generated offline following Flashback~\cite{lee2025flashback}.
All configurations share the same encoder, frame sampling, and causal inference protocol.
$^\star$Causal implementation, with same encoder as \methodname.
}
\resizebox{0.99\linewidth}{!}{%
\begin{tabular}{@{}l@{\hskip 1pt} | c@{\hskip 4pt}c c@{\hskip 6pt}c | c@{\hskip 6pt}c c@{\hskip 5pt}c@{}}
\toprule
\multirow{2}{*}{\textbf{Method}} &
\multicolumn{2}{c}{\textbf{XD-Violence}} &
\multicolumn{2}{c|}{\textbf{UCF-Crime}} &
\multicolumn{2}{c}{\textbf{StreetScene}} &
\multicolumn{2}{c@{}}{\textbf{ComplexVAD}} \\
& AUC & AP & AUC & AP & AUC & AP & AUC & AP \\
\midrule

Flashback$^\star$ &
86.37 & 57.71 &
81.50 & 19.98 &
50.77 & 30.20 &
53.74 & 15.60 \\

\methodname w/ static captions &
87.99 & 66.16 &
84.30 & 37.68 &
50.02 & 29.32 &
60.78 & 19.30 \\

\midrule

\multicolumn{1}{@{}>{\columncolor{ourcolor}[0pt][13pt]}l@{\hskip 1pt}|}{\methodname (full)} &
\multicolumn{1}{>{\columncolor{ourcolor}[0pt][13pt]}c@{\hskip 4pt}}{\textbf{92.45}} & \multicolumn{1}{>{\columncolor{ourcolor}[0pt][13pt]}c}{\textbf{80.04}} &
\multicolumn{1}{>{\columncolor{ourcolor}[0pt][13pt]}c@{\hskip 6pt}}{\textbf{84.45}} & \multicolumn{1}{>{\columncolor{ourcolor}[0pt][13pt]}c|}{\textbf{38.12}} &
\multicolumn{1}{>{\columncolor{ourcolor}[0pt][13pt]}c@{\hskip 6pt}}{\textbf{59.42}} & \multicolumn{1}{>{\columncolor{ourcolor}[0pt][13pt]}c}{\textbf{36.64}} &
\multicolumn{1}{>{\columncolor{ourcolor}[0pt][13pt]}c@{\hskip 5pt}}{\textbf{61.31}} & \multicolumn{1}{>{\columncolor{ourcolor}[0pt][0pt]}c@{}}{\textbf{23.83}} \\
\bottomrule
\end{tabular}%
}
\label{tab:static_memory}
\end{table}

\noindent\textbf{Dynamic Hypotheses \vs\ Static Captions.}
A central feature of \methodname is its ability to build a scene-adaptive reference during inference, rather than relying on fixed captions (\cref{sec:generation}).
To evaluate its contribution, we replace the dynamic Hypothesis Bank with $250{,}000$ captions generated offline following Flashback~\cite{lee2025flashback}, while keeping our encoder and scoring logic unchanged (\cref{tab:static_memory}).
For completeness, we also evaluate a causal adaptation of Flashback on the same static captions, using the same encoder and frame sampling as \methodname.
Beyond XD-Violence and UCF-Crime, we include two benchmarks where anomalies depend strongly on the context: StreetScene~\cite{ramachandra2020street}, which includes location-dependent events such as jaywalking, and ComplexVAD~\cite{mumcu2025complexvad}, which focuses on interactions between objects.

As shown in \cref{tab:static_memory}, our dynamic bank achieves the highest AUC and AP across all four benchmarks.
Compared with static captions, it improves AUC and AP by $4.46$ and $13.88$ points on XD-Violence, $9.40$ and $7.32$ on StreetScene, and $0.53$ and $4.53$ on ComplexVAD.
Notably, these improvements are obtained with a substantially more compact reference: the largest bank built by \methodname on UCF-Crime contains only $2{,}402$ entries, approximately $104$ times fewer than the static captions.
Overall, results support the advantage of constructing a compact, scene-conditioned reference over relying on a large set of scene-independent captions.

\input{tables/ablation_anomalous_hypotheses}

\noindent\textbf{Contextualization of Anomalous Hypotheses.}
We investigate the contribution of grounding anomalous hypotheses in plausible normal continuations of the observed scene.
Our default strategy ($\Gamma$-name) combines each predicted anomaly type $a_i$ with a normal hypothesis $h_j^n$ using the template $\Gamma$.
We compare it with three alternatives (\Cref{tab:ablation_strategy}).
The uncontextualized baseline (\emph{w/o context}) encodes each predicted anomaly type independently, as ``\textit{Anomalous scene: $a_i$.}''
The $\Gamma$-desc.\ variant replaces the predicted anomaly name with a one-sentence description $d(a_i)$ in the same template.
Finally, $\phi$-desc.\ performs contextualization directly in the embedding space, combining the anomaly description and normal-hypothesis embedding as $(1-\lambda)\phi_{\mathrm{txt}}(d(a_i)) +\lambda\bar{h}_j^n$.

As shown in \cref{tab:ablation_strategy}, contextualizing anomaly types yields substantial improvements over the uncontextualized baseline: $\Gamma$-name increases AUC and AP by $13.07$ and $22.98$ points on XD-Violence, and by $4.46$ and $10.71$ points on UCF-Crime.
The three contextualized variants achieve much closer results, spanning only $1.15$ AUC points on XD-Violence and $2.45$ on UCF-Crime, with no alternative outperforming $\Gamma$-name on more than one metric.
These findings show that grounding anomaly types in plausible scene continuations is the main source of improvement, while the precise representation of this grounding has a smaller impact.
We therefore adopt $\Gamma$-name, which achieves strong performance through a simple textual template, without requiring additional descriptions or embedding interpolation.

\begin{figure}[t]
\centering
\includegraphics[width=0.95\linewidth]{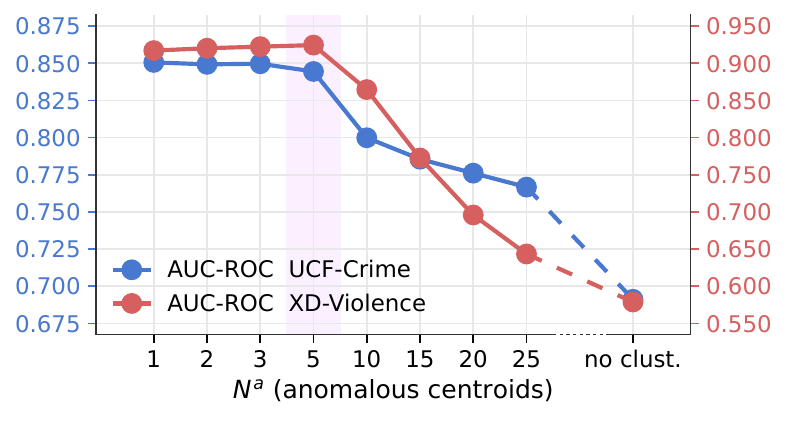}
\caption{%
\textbf{Effect of the number of anomalous centroids $N^a$}, with $N^n=5$.
\textit{no clust.}: all anomalous hypotheses are retained.
}
\label{fig:centroids}
\end{figure}

\noindent\textbf{Balancing Anomalous Hypotheses.}
Each generation cycle produces $|\mathcal{A}|\cdot N^n$ contextualized anomalous candidates, which $k$-means compresses into $N^a$ centroids.
Beyond reducing the number of entries, $N^a$ controls the anomalous-to-normal ratio in the Hypothesis Bank.

As depicted in \cref{fig:centroids}, AUC remains stable for $N^a \leq 5$, varying by at most $0.74$ points on XD-Violence and $0.61$ on UCF-Crime.
Increasing the number of anomalous centroids beyond the $N^n=5$ normal hypotheses progressively reduces accuracy, reaching $64.34$ and $76.67$ AUC, respectively, at $N^a=25$.
Without clustering, the variable number of anomalous candidates leads to AUC reductions of $34.27$ points on XD-Violence and $15.24$ on UCF-Crime.
Thus, centroid compression serves two complementary purposes: it bounds the number of anomalous entries added per cycle and maintains a controlled balance between normal and anomalous evidence.
We adopt $N^a=N^n=5$ throughout.

\begin{figure}[t]
\centering
\includegraphics[width=0.95\linewidth]{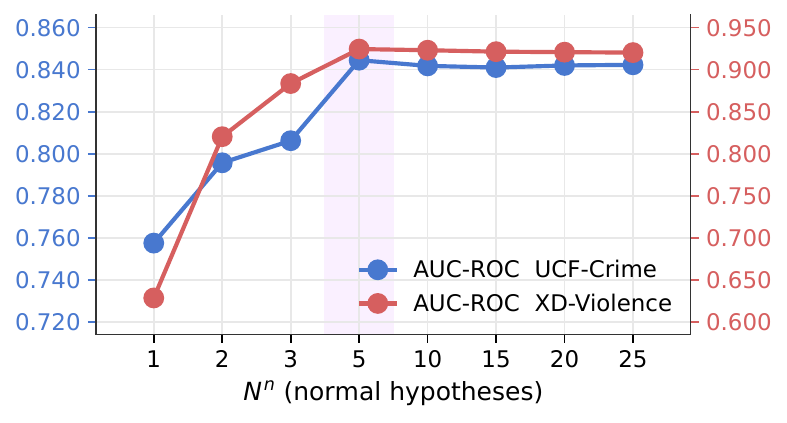}
\caption{%
\textbf{Effect of the number of normal hypotheses $N^n$} per generation cycle, with $N^a=5$.
}
\label{fig:n_normal}
\end{figure}

\noindent\textbf{Number of Normal Hypotheses.}
We study how many normal hypotheses are needed to construct an effective scene reference.
Increasing $N^n$ from $1$ to $5$ improves AUC steeply from $62.85$ to $92.45$ on XD-Violence and from $75.75$ to $84.45$ on UCF-Crime (\cref{fig:n_normal}).
Performance then saturates, remaining within $0.42$ AUC points of the $N^n=5$ configuration up to $N^n=25$.
This indicates that a compact set of normal hypotheses is sufficient to obtain the benefits of scene-conditioned matching.
We therefore set $N^n = 5$, as the bank grows five times more slowly than with $N^n = 25$, with no loss in detection accuracy.

\begin{table}[t]
\setlength\extrarowheight{-2pt}
\centering
\caption{%
\textbf{Global \vs\ selective evidence aggregation.}
All scoring strategies use the same dynamically constructed Hypothesis Bank.
\emph{Top-$k$} restricts softmax to the $k$ most similar entries, while \emph{per-label maximum} uses the highest similarity within each label.
}
\resizebox{0.87\linewidth}{!}{%
\begin{tabular}{@{}l | c@{\hskip 6pt}c c@{\hskip 6pt}c@{}}
\toprule
\multirow{2}{*}{\textbf{Evidence aggregation}}
& \multicolumn{2}{c}{\textbf{XD-Violence}}
& \multicolumn{2}{c@{}}{\textbf{UCF-Crime}} \\
& AUC & AP & AUC & AP \\
\midrule
Top-$1$ softmax
& 61.26 & 27.95 & 60.08 & 9.33 \\
Top-$10$ softmax
& 85.29 & 55.46 & 71.97 & 13.67 \\
Top-$100$ softmax
& 91.15 & 74.47 & 73.75 & 13.40 \\
Per-label maximum
& 90.52 & 75.78 & 83.13 & 37.55 \\
\midrule
\rowcolor{ourcolor}
Global softmax (\methodname)
& \textbf{92.45} & \textbf{80.04}
& \textbf{84.45} & \textbf{38.12} \\
\bottomrule
\end{tabular}%
}
\label{tab:scoring_main}
\end{table}

\noindent\textbf{Evidence-Matching Strategy.}
We compare the global softmax of \cref{eq:score} with two alternatives: a softmax restricted to the $k$ most similar entries (top-$k$), and scoring based on the largest similarity within each label.
All experiments use the same Hypothesis Bank.

As shown in \cref{tab:scoring_main}, computing the score across the entire Hypothesis Bank consistently achieves the highest AUC and AP on both benchmarks.
Compared with the strongest alternative, it improves AUC and AP by $1.30$ and $4.26$ points on XD-Violence, and by $1.32$ and $0.57$ points on UCF-Crime.
Nearest-neighbour scoring ($k=1$) obtains $61.26$ AUC on XD-Violence and $60.08$ on UCF-Crime.
Increasing the retrieval set improves performance: top-$100$ comes within $1.30$ AUC points of the global softmax on XD-Violence, but remains $10.70$ points below it on UCF-Crime.
These findings support the proposed formulation, in which multiple normal and anomalous hypotheses contribute jointly to the anomaly score, rather than individual high-similarity matches determining the prediction.
Importantly, this scoring method requires neither additional MLLM inference nor temporal score refinement, preserving the efficiency and causal operation of \methodname.
Moreover, Appendix~\ref{app:params} shows that AUC is robust to the choice of softmax temperature $\tau$.

\begin{figure}[t]
\centering
\includegraphics[width=1.0\linewidth]{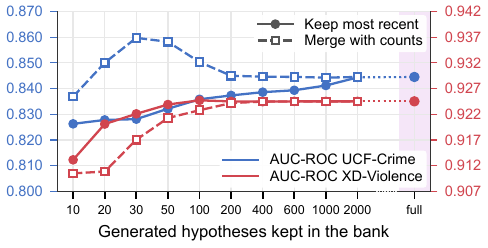}
\caption{%
\textbf{Bounding the Hypothesis Bank.}
AUC as a function of the maximum number $K$ of generated hypotheses kept in the bank; \emph{full}: unbounded bank.
}
\label{fig:bank_bound}
\end{figure}

\noindent\textbf{Bounding the Hypothesis Bank.}
At each generation cycle, \methodname adds $N^n + N^a = 10$ hypotheses to the bank.
Although our default configuration retains all generated hypotheses throughout a video, our Hypothesis Bank can also operate under a fixed memory budget.
We evaluate two policies that limit the bank to at most $K$ generated entries (excluding the two initial hypotheses in $\mathcal{B}_0$).
The first uses a sliding window, retaining only the most recent hypotheses within this budget.
The second progressively compresses the bank by merging similar hypotheses of the same label, preserving a compact representation of historical information.
Specifically, whenever one label exceeds 50\% of the entries, its two most similar are replaced by their multiplicity-weighted mean.
In \cref{eq:score}, each merged entry is weighted by the number of hypotheses it represents.

As shown in \cref{fig:bank_bound}, the Hypothesis Bank can be bounded with minimal impact on detection accuracy.
In particular, merging down to $K=400$ generated hypotheses keeps AUC within $0.03$ points of the unbounded configuration on both benchmarks, whereas keeping only the most recent ones loses $0.59$ points on UCF-Crime with the same budget.
Thus, \methodname can process long-running streams under a fixed memory budget without compromising accuracy.

\begin{table}[t]
\setlength\extrarowheight{-2pt}
\centering
\caption{%
\textbf{Choice of the Hypothesis Generator $\psi$.}
Evaluated under the same embedding model and hypothesis generation schedule.
}
\resizebox{\linewidth}{!}{%
\begin{tabular}{@{}lccccc@{}}
\toprule
\multirow{2}{*}{\textbf{Generator $\psi$}}
& \multirow{2}{*}{\textbf{Setting}}
& \multicolumn{2}{c}{\textbf{XD-Violence}}
& \multicolumn{2}{c}{\textbf{UCF-Crime}} \\[-2pt]
\cmidrule(lr){3-4}
\cmidrule(l){5-6}
& & AUC & AP & AUC & AP \\[-2pt]
\midrule
\rowcolor{ourcolor}
Qwen3-VL-8B-Instruct & 16-bit
& \textbf{92.45} & \textbf{80.04}
& \textbf{84.45} & \textbf{38.12} \\
Qwen3-VL-8B-Instruct & FP8
& 92.24 & 80.00 & 82.98 & 37.77 \\
Qwen3.5-2B & 16-bit
& 91.25 & 76.95 & 81.70 & 30.94 \\[-2pt]
\bottomrule
\end{tabular}%
}
\label{tab:psi}
\end{table}

\noindent\textbf{Choice of the MLLM.}
We assess the robustness of \methodname to the choice of Hypothesis Generator $\psi$ while keeping the embedding model and scoring rule fixed (\cref{tab:psi}).
The proposed framework achieves competitive accuracy across generators of different sizes and precisions.
Quantizing Qwen3-VL-8B-Instruct to FP8 changes AUC by only $0.21$ points on XD-Violence and $1.47$ on UCF-Crime, while the substantially smaller Qwen3.5-2B loses $1.20$ and $2.75$ points.
These results indicate that the proposed hypothesis-based formulation can operate effectively with different generative models, including compact and quantized alternatives.
Runtime results and further ablations are in App.~\ref{app:latency}, \ref{app:ablations}, and~\ref{app:scores}.

%% file: tables/ablation_anomalous_hypotheses.tex
\begin{table}[t]
\setlength\extrarowheight{-2pt}
\centering
\caption{%
\textbf{Effect of anomalous hypothesis contextualization.}
\emph{w/o context} encodes anomaly types independently.
$\Gamma$ grounds predicted anomaly names (\emph{name}) or descriptions (\emph{desc.}) in normal hypotheses through a textual template, whereas $\phi$ combines embeddings by interpolation with weight $\lambda$ on the normal hypothesis.
}
\label{tab:ablation_strategy}
\resizebox{0.80\linewidth}{!}{%
\begin{tabular}{@{}l | cc | cc@{}}
\toprule
\multirow{2}{*}{\textbf{Contextualization}}
& \multicolumn{2}{c|}{\textbf{XD-Violence}}
& \multicolumn{2}{c}{\textbf{UCF-Crime}} \\[-2pt]
& AUC & AP & AUC & AP \\[-2pt]
\midrule
w/o context
& 79.38 & 57.06 & 79.99 & 27.41 \\[-2pt]
\midrule
\rowcolor{ourcolor}
$\Gamma$-name
& \underline{92.45} & \textbf{80.04}
& \textbf{84.45} & \textbf{38.12} \\
$\Gamma$-desc.
& \textbf{92.63} & \underline{79.16}
& \underline{83.64} & \underline{36.25} \\[-2pt]
\midrule
$\phi$-desc.\ ($\lambda=0.5$)
& 92.28 & 78.71
& 82.00 & 29.72 \\
$\phi$-desc.\ ($\lambda=0.8$)
& 91.48 & 77.68
& 82.06 & 30.63 \\[-2pt]
\bottomrule
\end{tabular}%
}
\end{table}

%% file: sections/7_conclusions.tex
\section{Conclusion}

In this work, we propose \methodname, a training-free framework for online video anomaly detection that jointly satisfies causal inference, real-time throughput, and scene-adaptive anomaly detection.
The Hypothesis Generator asynchronously queries a frozen MLLM to produce scene-specific normal hypotheses and contextualized anomalous hypotheses.
In parallel, the Evidence Matching module scores each incoming frame by cross-modal matching against the Hypothesis Bank, producing frame-level anomaly scores without autoregressive computation or post-hoc temporal smoothing.
Experiments on UCF-Crime and XD-Violence show that \methodname achieves state-of-the-art performance among online training-free methods, while remaining competitive with offline approaches that exploit future context or batch processing.
Future work will explore a tighter integration between the generation and decision branches, allowing the system to actively generate new hypotheses under ambiguous evidence and prune irrelevant ones.

%% file: sections/Acknowledgements.tex
\section*{Acknowledgments}
The authors acknowledge the CINECA award under the ISCRA initiative for the availability of high-performance computing resources and support.
This work has received funding from the European Union's Horizon projects ELIAS (No. 101120237), ELLIOT (No. 101214398), Swarmchestrate (No. 101135012), and IAMI (No. 101168272).
This work was carried out in the Vision and Learning joint laboratory of FBK and UniTN.

%% file: sections/LLM_statement.tex
\section*{LLM Usage Statement}
Claude (Anthropic), ChatGPT (OpenAI), and Gemini (Google) were used as supporting tools at various stages of this work. Their contributions included aiding
the literature review, assisting with experimental code development,
and reproducing methods described in previous studies when
implementations were not publicly available. They were also used
during manuscript preparation to improve the clarity and structure
of the text and to support figure creation. All interactions with
these tools were initiated and guided by the authors. Research
objectives, methodological choices, experimental procedures, and
the interpretation of results were determined independently by
the authors, who retain full responsibility for the manuscript
and all accompanying code and figures.

%% file: sections/8_supplementary.tex
\clearpage
\setcounter{page}{1}
\maketitlesupplementary
\appendix

This Appendix is organised as follows.
\Cref{app:impl} details the implementation of \methodname, and \Cref{app:latency} reports the runtime experiments.
\Cref{app:ablations} presents further ablations, and \Cref{app:scores} analyses the scores of \methodname.
Finally, \Cref{app:qualitative} shows qualitative examples, and \Cref{app:limitations} discusses limitations, broader impact, and reproducibility.

\section{Additional Implementation Details}
\label{app:impl}

\subsection{Evaluation Configuration}
\label{app:config}

The video encoder $\phi_{\mathrm{vid}}$ takes a context of $M=8$ frames, and contexts do not overlap.
Scoring is causal: each frame is assigned the most recent score available, which is held until the next one is produced.
We apply no temporal post-processing and set the softmax temperature to $\tau=0.1$.

A generation cycle starts every $15$\,s of video on all datasets; \Cref{app:cadence} reports accuracy at other intervals.
The bank is initialised with the two generic entries described in \Cref{sec:bank}, which are retained throughout the video.

\subsection{Asynchronous Hypothesis Bank Updates}
\label{app:async}

The Hypothesis Bank $\mathcal{B}$ is an immutable table of embeddings and labels, accessed through a single pointer.
The Hypothesis Generator builds $\mathcal{B}_\ell = \mathcal{B}_{\ell-1} \cup \bar{\mathcal{H}}_\ell$ in a separate buffer and replaces the pointer in one atomic operation.
Evidence Matching reads the pointer once before scoring each context, so it always sees a complete bank and needs no lock.

\subsection{Model Prompts}
\label{app:prompts}

\Cref{tab:prompt_anomaly,tab:prompt_normal} report the two prompts issued to $\psi$ at each generation cycle; angle-bracketed variables are replaced at run time.
Besides the anomaly types $\mathcal{A}$, $P_{\mathrm{anom}}$ returns a description of the scene, which is passed to $P_{\mathrm{norm}}$; from the second cycle onwards, $P_{\mathrm{anom}}$ is preceded by the scene descriptions of up to three previous cycles.
$P_{\mathrm{norm}}$ is decoded in five parallel completions of five hypotheses each, from which the first $N^n = 5$ unique hypotheses are kept.
$P_{\mathrm{norm}}$ asks for ordinary events that the camera may record in the next few seconds, starting from the people, vehicles and layout visible in the frame.
Since a frame sampled during an anomaly could otherwise place that anomaly among the normal hypotheses, $P_{\mathrm{norm}}$ is instructed to ignore any incident in the frame and to describe how the place ordinarily continues.
All replies use structured (JSON) decoding.
The $\Gamma$-desc. and $\phi$-desc. variants of \Cref{tab:ablation_strategy} use a one-sentence description $d(a)$ of each category instead of its name.

\section{Inference Latency Benchmark}
\label{app:latency}

\subsection{Setup and Protocol}
\label{app:setup}

\noindent\textbf{Hardware.}
The runtime results of \Cref{sec:experiments} are measured on an NVIDIA RTX\,3090 ($24$\,GiB).
We additionally evaluate runtime on an NVIDIA L40S ($48$\,GiB) and on an NVIDIA A100, the GPU used for the ablations.

\noindent\textbf{Compared methods.}
We compare \methodname{} with LAVAD~\cite{zanella2024harnessing}, in its offline and online versions, EventVAD~\cite{shao2025eventvad}, Flashback~\cite{lee2025flashback}, SphereVAD~\cite{huang2026spherevad}, MoniTor~\cite{yang2025monitor}, and PANDA~\cite{yang2025panda}.
LAVAD, EventVAD, SphereVAD and MoniTor are run with their public code.
Flashback and PANDA are reported with the runtime of their papers, Flashback on an RTX\,3090 and on an L40S, PANDA on an A6000.
MoniTor and PANDA call externally hosted models, so their runtime also depends on the server and on the network.
ASK-Hint~\cite{zou2026unlocking} and NOVA~\cite{yin2026nova} are excluded because their code is not public.

\noindent\textbf{Benchmarking protocol.}
Each method with public code runs with its official implementation and checkpoints, in the released precision, on an otherwise idle GPU.
Timings exclude model loading and compilation.
For \methodname, videos are streamed from local disk at their native frame rate.
GPU time is measured with CUDA events, and wall-clock time after synchronising the device; peak memory is read from NVML and includes the CUDA contexts.
For every method, we report the processing time per processed frame, \ie, its total processing time divided by the number of frames it processes.

\subsection{\methodname on an \texorpdfstring{RTX\,3090}{RTX 3090}}
\label{app:profile}

\Cref{tab:profile} profiles the configuration of \Cref{sec:experiments} on a single RTX\,3090, with $\psi$ (Qwen3-VL-8B-Instruct) and Evidence Matching (Qwen3-VL-Embedding-2B) running concurrently on the same GPU, both in \texttt{bfloat16}; the FP8 columns run $\psi$ in FP8 instead.
UCF-Crime is streamed at $30$\,fps and $320{\times}240$, XD-Violence at $24$\,fps and $640{\times}360$, and $\psi$ runs continuously, so that the two components always share the GPU.
The encoder reads $572$ visual tokens per context on UCF-Crime and $960$ on XD-Violence, \ie, $3.3$ and $5.4$ TFLOPs per context.

Evidence Matching encodes a context while its frames arrive, and $\psi$ pauses its decoding while Evidence Matching runs; the resulting runtime per processed frame is in the RTX\,3090 column of \Cref{tab:gpus}.

Even with Evidence Matching on the same GPU, a cycle of $\psi$ ends well within the $15$\,s interval, also at the $95$th percentile, and the whole system fits in the $24$\,GiB of a consumer GPU, mostly taken by the weights of $\psi$ ($16.8$\,GiB) and of the encoder ($4.0$\,GiB).
Running $\psi$ in FP8 shortens a cycle by more than a third and frees $6$\,GiB.

\providecommand{\pctl}[1]{{\scriptsize\textcolor{black!60}{(#1)}}}
\begin{table}[t]
\centering
\caption{\textbf{Runtime and memory of \methodname on an RTX\,3090.}
\emph{Alone}: $\psi$ only, with cycles pooled over the two datasets. \emph{Concurrent}: $\psi$ and Evidence Matching on the same GPU.
Memory is the peak usage; cycle durations are medians, with the $95$th percentile in parentheses.}
\footnotesize
\begin{tabular*}{\linewidth}{@{\extracolsep{\fill}}l l | c c c c@{}}
\toprule
 & & \multicolumn{2}{c}{\textbf{$\psi$ Alone}} & \multicolumn{2}{c@{}}{\textbf{Concurrent}} \\
 & & 16-bit & FP8 & 16-bit & FP8 \\
\midrule
\midrule
\multicolumn{2}{@{}l|}{Memory (GiB)} & 20.3 & 13.9 & 23.2 & 17.2 \\
\midrule
\multirow{2}{*}{Cycle (s)} & UCF & \multirow{2}{*}{9.3 \pctl{10.3}} & \multirow{2}{*}{5.4 \pctl{6.4}} & 11.1 \pctl{13.6} & 7.1 \pctl{8.2} \\
 & XD & & & 11.8 \pctl{14.0} & 7.3 \pctl{8.8} \\
\bottomrule
\end{tabular*}
\label{tab:profile}
\end{table}

\subsection{Other GPUs}
\label{app:gpus}

\begin{figure}[t]
\centering
\includegraphics[width=0.99\linewidth]{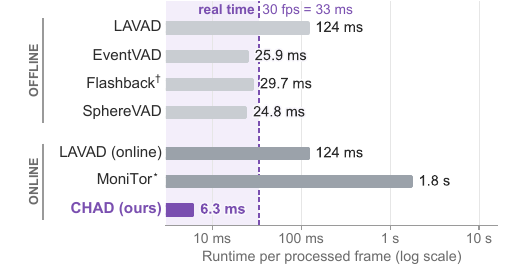}
\caption{%
\textbf{Average per-frame runtime of training-free VAD methods} on an NVIDIA L40S.
$^\star$Part of the model relies on an externally hosted API.
$^\dagger$Reported by the authors on an L40S.}
\label{fig:latency_l40s}
\end{figure}

\Cref{tab:gpus} repeats the runtime and memory measurements on an NVIDIA L40S and an NVIDIA A100, with the same videos, scheduling and precision as \Cref{app:profile}.
On these data-centre GPUs, the runtime per processed frame is $2$ to $3\times$ lower than on the RTX\,3090, and a cycle of $\psi$ (not reported in the table) stays well below the $15$\,s interval, with a median of at most $11.2$\,s in 16-bit and less in FP8.
On the L40S (\Cref{fig:latency_l40s}), \methodname takes $6.3$\,ms per processed frame, about $20\times$ less than LAVAD (online) and $285\times$ less than MoniTor, and less than every offline method.

\section{Extended Ablation Studies}
\label{app:ablations}

All experiments in this section use the configuration of \Cref{sec:experiments} unless stated otherwise.

\begin{table}[t]
\centering
\caption{\textbf{\methodname on three GPUs.}
Runtime per processed frame, as in \Cref{sec:experiments}, with $\psi$ and Evidence Matching running together on the same GPU in 16-bit. Memory is the peak usage.}
\footnotesize
\setlength{\tabcolsep}{3pt}
\begin{tabular*}{\linewidth}{@{\extracolsep{\fill}}l l | c c c@{}}
\toprule
 & & \textbf{RTX\,3090} & \textbf{L40S} & \textbf{A100} \\
\midrule
\midrule
\multirow{2}{*}{Runtime (ms/frame)} & XD & 20.4 & 7.0 & 8.3 \\
 & UCF & 13.4 & 6.3 & 5.9 \\
\midrule
\multicolumn{2}{@{}l|}{Memory (GiB)} & 23.2 & 23.1 & 23.8 \\
\bottomrule
\end{tabular*}
\label{tab:gpus}
\end{table}

\subsection{Softmax Temperature}
\label{app:params}

\begin{table}[t]
\centering
\caption{\textbf{Softmax temperature $\tau$ of \Cref{eq:score}.}}
\resizebox{0.99\linewidth}{!}{%
\begin{tabular}{@{}l | c@{\hskip 5pt}c c@{\hskip 5pt}c@{}}
\toprule
\multirow{2}{*}{\textbf{Temperature}} & \multicolumn{2}{c}{\textbf{XD-Violence}} & \multicolumn{2}{c@{}}{\textbf{UCF-Crime}} \\
 & AUC (\%)$\uparrow$ & AP (\%)$\uparrow$ & AUC (\%)$\uparrow$ & AP (\%)$\uparrow$ \\
\midrule
\midrule
$\tau = 0.01$ & 90.85 & 76.35 & 83.48 & 37.92 \\
$\tau = 0.02$ & 91.41 & 77.78 & 83.76 & \textbf{39.28} \\
$\tau = 0.05$ & 92.29 & 79.71 & 84.16 & 39.13 \\
\rowcolor{ourcolor} $\tau = 0.1$ (\methodname) & \textbf{92.45} & \textbf{80.04} & 84.45 & 38.12 \\
$\tau = 0.2$ & 92.37 & 79.85 & \textbf{84.53} & 36.95 \\
$\tau = 0.5$ & 92.25 & 79.57 & 84.49 & 35.90 \\
\bottomrule
\end{tabular}%
}
\label{tab:decision_tau}
\end{table}

\Cref{tab:decision_tau} varies the temperature $\tau$ of \Cref{eq:score}.
For $\tau \in [0.05, 0.5]$, AUC varies by at most $0.20$ points on XD-Violence and $0.37$ on UCF-Crime.
Lower temperatures concentrate the softmax on the most similar hypotheses, as in the top-$k$ scoring of \Cref{tab:scoring_main}, and at $\tau = 0.01$ AUC decreases by $1.60$ and $0.97$ points relative to $\tau = 0.1$.
AP on UCF-Crime is more sensitive to $\tau$ and ranges from $35.90$ to $39.28$.

\subsection{Scoring Alternatives}
\label{app:scoring}

\begin{table}[t]
\centering
\caption{\textbf{Scoring with one entry per anomaly type.}
Below the line, one mean embedding per anomaly type replaces the anomalous centroids.
\emph{Label-balanced}: softmax weights averaged within each label. \emph{Mean} / \emph{Largest}: types scored separately, then averaged / maximised.}
\resizebox{0.99\linewidth}{!}{%
\begin{tabular}{@{}l | c@{\hskip 5pt}c c@{\hskip 5pt}c@{}}
\toprule
\multirow{2}{*}{\textbf{Score}} & \multicolumn{2}{c}{\textbf{XD-Violence}} & \multicolumn{2}{c@{}}{\textbf{UCF-Crime}} \\
 & AUC (\%)$\uparrow$ & AP (\%)$\uparrow$ & AUC (\%)$\uparrow$ & AP (\%)$\uparrow$ \\
\midrule
\midrule
\rowcolor{ourcolor} Softmax over the bank (\methodname) & \textbf{92.45} & \textbf{80.04} & \textbf{84.45} & \textbf{38.12} \\
\midrule
Label-balanced softmax & 92.44 & 79.87 & 83.48 & 33.55 \\
Mean over types & 90.54 & 76.05 & 81.58 & 27.87 \\
Largest type score & 91.29 & 77.28 & 81.85 & 32.55 \\
\bottomrule
\end{tabular}%
}
\label{tab:scoring}
\end{table}

\Cref{tab:scoring} keeps the hypotheses of \methodname and replaces the $k$-means centroids of each cycle with one mean embedding per anomaly type.
When the softmax weights are averaged within each label, so that normal and anomalous evidence keep equal weight, this variant matches \methodname on XD-Violence but is less accurate on UCF-Crime.
Treating each anomaly type as a separate class is less accurate on both benchmarks, which supports matching each context against all normal and anomalous hypotheses jointly, as in \Cref{eq:score}.
Every variant remains within $3$ AUC points of \methodname, which is the most accurate on all four metrics, so its accuracy does not heavily hinge on the scoring rule.

\subsection{Effect of the Visual Encoder}
\label{app:encoders}

We assess the effect of the visual encoder by replacing Qwen3-VL-Embedding-2B~\cite{li2026qwen3} with ImageBind~\cite{girdhar2023imagebind} and Perception\-Encoder~\cite{bolya2025perception}, each paired with the text encoder of its own family, while keeping the Hypothesis Generator and the scoring rule fixed (\Cref{tab:ablation_encoder}).
Both alternatives are image encoders, so each context is represented by one of its frames.
On XD-Violence, \methodname remains accurate with all three encoders: Perception\-Encoder reaches $92.77$ AUC and $80.69$ AP, within $0.32$ and $0.65$ points of Qwen3-VL-Embedding, and ImageBind reaches $87.10$ AUC.
On UCF-Crime, Qwen3-VL-Embedding, the only one that encodes the frames of a context jointly, achieves the highest AUC and AP, $84.45$ and $38.12$.
We therefore adopt Qwen3-VL-Embedding-2B, which is the most accurate or within $0.65$ points of the best on every metric.

\input{tables/ablation_encoder}

\subsection{Generation Cadence}
\label{app:cadence}

\begin{figure}[t]
\centering
\includegraphics[width=0.99\linewidth]{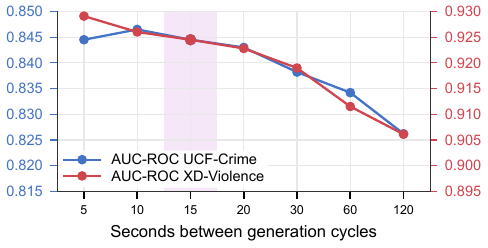}
\caption{\textbf{Generation cadence.} AUC with one generation cycle every $c$ seconds; the shaded band marks the $c = 15$\,s of \Cref{tab:main}.}
\label{fig:cadence}
\end{figure}

\Cref{fig:cadence} varies the interval $c$ between consecutive generation cycles from $5$ to $120$\,s.
On XD-Violence, AUC decreases steadily with the interval: $c = 5$\,s adds $0.46$ points over $15$\,s, while $30$ and $120$\,s lose $0.55$ and $1.84$.
On UCF-Crime, AUC stays within $0.20$ points of $84.45$ from $5$ to $20$\,s, then falls to $83.82$ at $30$\,s and $82.62$ at $120$\,s.
Three times as many calls to $\psi$ as at $15$\,s thus add $0.46$ AUC points on XD-Violence and none on UCF-Crime, while eight times fewer cost less than $2$ points on both.
We use $15$\,s, which a single RTX\,3090 sustains (\Cref{tab:profile}).

\subsection{Accuracy over Video Time}
\label{app:warmup}

\begin{table}[t]
\centering
\caption{\textbf{Accuracy over video time}, computed on the frames in each interval since the start of the video.}
\footnotesize
\begin{tabular*}{\linewidth}{@{\extracolsep{\fill}}l | c c c c@{}}
\toprule
\multirow{2}{*}{\textbf{Video time}} & \multicolumn{2}{c}{\textbf{XD-Violence}} & \multicolumn{2}{c@{}}{\textbf{UCF-Crime}} \\
 & AUC (\%)$\uparrow$ & AP (\%)$\uparrow$ & AUC (\%)$\uparrow$ & AP (\%)$\uparrow$ \\
\midrule
\midrule
$0$--$15$\,s & 88.04 & 74.04 & 81.63 & 20.26 \\
$15$--$30$\,s & 89.16 & 77.14 & 81.75 & 26.25 \\
$30$--$45$\,s & 90.30 & 78.58 & 83.98 & 40.89 \\
After $135$\,s & 96.01 & 85.98 & 86.80 & 46.48 \\
\bottomrule
\end{tabular*}
\label{tab:warmup}
\end{table}

\Cref{tab:warmup} groups the frames by the time elapsed since the start of the video.
AUC and AP increase with video time on both benchmarks, consistent with the Hypothesis Bank accumulating hypotheses over successive cycles: on UCF-Crime, AUC rises from $81.63$ to $86.80$ and AP from $20.26$ to $46.48$.

\subsection{Effects of Anomaly Examples}
\label{app:taxfree}

Step~B of $P_{\mathrm{anom}}$ lists example anomaly types (\Cref{tab:prompt_anomaly}).
\Cref{tab:taxfree} removes them, so that $\psi$ names up to six anomaly types in its own words, which enter $\Gamma$ verbatim.
Without examples, \methodname outperforms LAVAD~\cite{zanella2024harnessing} on both benchmarks, in both its online and its offline form, even though the latter observes each video in full before scoring it.
On XD-Violence, it also outperforms MoniTor~\cite{yang2025monitor}, which lists anomaly categories in its prompt.
The examples further improve accuracy, as they align the vocabulary of the anomalous hypotheses with the annotated events.
The Hypothesis Bank is therefore effective with the anomaly types that $\psi$ proposes on its own, and the examples act as a refinement.

\begin{table}[t]
\centering
\caption{\textbf{\methodname without anomaly examples.}}
\resizebox{0.99\linewidth}{!}{%
\begin{tabular}{@{}l c | c c c c@{}}
\toprule
\multicolumn{2}{@{}c|}{\multirow{2}{*}{\textbf{Method}}} & \multicolumn{2}{c}{\textbf{XD-Violence}} & \multicolumn{2}{c@{}}{\textbf{UCF-Crime}} \\
 & & AUC (\%)$\uparrow$ & AP (\%)$\uparrow$ & AUC (\%)$\uparrow$ & AP (\%)$\uparrow$ \\
\midrule
\midrule
\multicolumn{2}{@{}l|}{\textsc{\textbf{With anomaly examples}}} \\
\midrule
MoniTor~\cite{yang2025monitor} & Online & 79.11 & 55.01 & 82.57 & -- \\
\rowcolor{ourcolor} \textbf{\methodname~(Ours)} & Online & \textbf{92.45} & \textbf{80.04} & \textbf{84.45} & \textbf{38.12} \\
\midrule
\midrule
\multicolumn{2}{@{}l|}{\textsc{\textbf{Without anomaly examples}}} \\
\midrule
\rowcolor{gray!8} LAVAD~\cite{zanella2024harnessing} & Offline & 85.36 & 62.01 & 80.28 & -- \\
LAVAD (online)~\cite{zanella2024harnessing} & Online & 76.01 & 52.63 & 76.06 & -- \\
\rowcolor{ourcolor} \textbf{\methodname~(Ours)} & Online & \textbf{89.26} & \textbf{72.41} & \textbf{81.08} & \textbf{29.78} \\
\bottomrule
\end{tabular}%
}
\label{tab:taxfree}
\end{table}

\section{Score Analyses}
\label{app:scores}

\subsection{Latency-Aware and Soft-Label Metrics}
\label{app:delay}

\begin{table}[t]
\centering
\caption{\textbf{Latency-aware and soft-label metrics of~\cite{liu2025rethinking} on UCF-Crime.}
All metrics use the re-annotated labels of~\cite{liu2025rethinking}, so AP differs from the other tables. Training-based methods and LAVAD are quoted from~\cite{liu2025rethinking}. $^\ddagger$Our re-implementation.}
\setlength\extrarowheight{-2pt}
\resizebox{0.99\linewidth}{!}{%
\begin{tabular}{@{}l c | c c c c@{}}
\toprule
\multicolumn{2}{@{}c|}{\multirow{2}{*}{\textbf{Method}}} & \multicolumn{4}{c}{\textbf{UCF-Crime}} \\
 & & ProbAUC$\uparrow$ & AP$\uparrow$ & ProbAP$\uparrow$ & LaAP$\uparrow$ \\
\midrule
\midrule
\multicolumn{2}{l|}{\textsc{\textbf{Training-based}}} \\
\midrule
\rowcolor{gray!8} RTFM~\cite{tian2021weakly} & ICCV'21 & 0.864 & 0.239 & 0.434 & 0.480 \\
\rowcolor{gray!8} MGFN~\cite{chen2023mgfn} & AAAI'23 & 0.868 & 0.216 & 0.428 & \textbf{0.761} \\
\rowcolor{gray!8} CLIP-TSA~\cite{joo2023clip} & ICIP'23 & \textbf{0.920} & 0.272 & \underline{0.526} & 0.695 \\
\rowcolor{gray!8} VadCLIP~\cite{wu2024vadclip} & AAAI'24 & \underline{0.908} & 0.254 & \textbf{0.542} & \underline{0.740} \\
\midrule
\midrule
\multicolumn{2}{l|}{\textsc{\textbf{Training-Free Offline}}} \\
\midrule
\rowcolor{gray!8} LAVAD~\cite{zanella2024harnessing} & CVPR'24 & 0.847 & \underline{0.336} & 0.491 & 0.592 \\
\rowcolor{gray!8} Flashback$^\ddagger$~\cite{lee2025flashback} & arXiv'25 & 0.842 & 0.155 & 0.255 & 0.378 \\
\midrule
\midrule
\multicolumn{2}{l|}{\textsc{\textbf{Training-Free Online}}} \\
\midrule
\rowcolor{ourcolor} \textbf{\methodname~(Ours)} & -- & 0.895 & \textbf{0.363} & 0.523 & \underline{0.740} \\
\bottomrule
\end{tabular}%
}
\label{tab:laap}
\end{table}

\Cref{tab:laap} reports the latency-aware LaAP and the soft-label ProbAUC and ProbAP of~\cite{liu2025rethinking}, which are defined on a re-annotated UCF-Crime.
\methodname is the most accurate training-free method on the four metrics, with $0.740$ LaAP against $0.592$ for LAVAD and $0.378$ for our re-implementation of Flashback.
Among the training-based methods, MGFN reaches a higher LaAP ($0.761$), VadCLIP the same as \methodname, and none a higher AP.
At a threshold with a $5\%$ false-positive rate on normal frames, the score exceeds the threshold within $893$ of the $1{,}238$ annotated anomalous segments of XD-Violence and $90$ of the $156$ of UCF-Crime, with a median delay from the annotated onset of $0.6$\,s and $1.3$\,s.

\section{Qualitative Results}
\label{app:qualitative}

\begin{figure*}[tp]
    \centering
    \includegraphics[width=\linewidth]{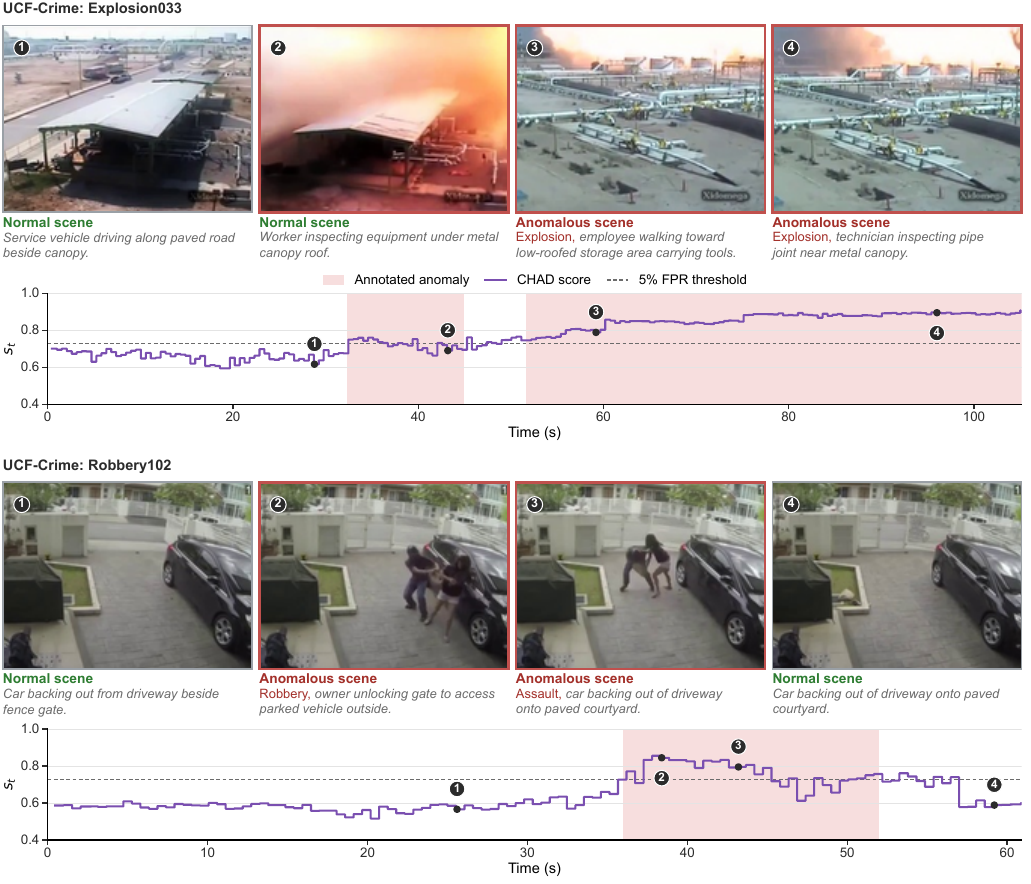}
    \caption{\textbf{Qualitative results on UCF-Crime.} The curve is the score $s_t$ of \methodname, shaded regions mark the annotated anomalies, and the dashed line is the threshold at a $5\%$ false-positive rate. Below each numbered keyframe are the predicted label and the best-matching hypothesis.}
    \label{fig:qual-ucf}
\end{figure*}

\begin{figure*}[p]
    \centering
    \includegraphics[width=\linewidth]{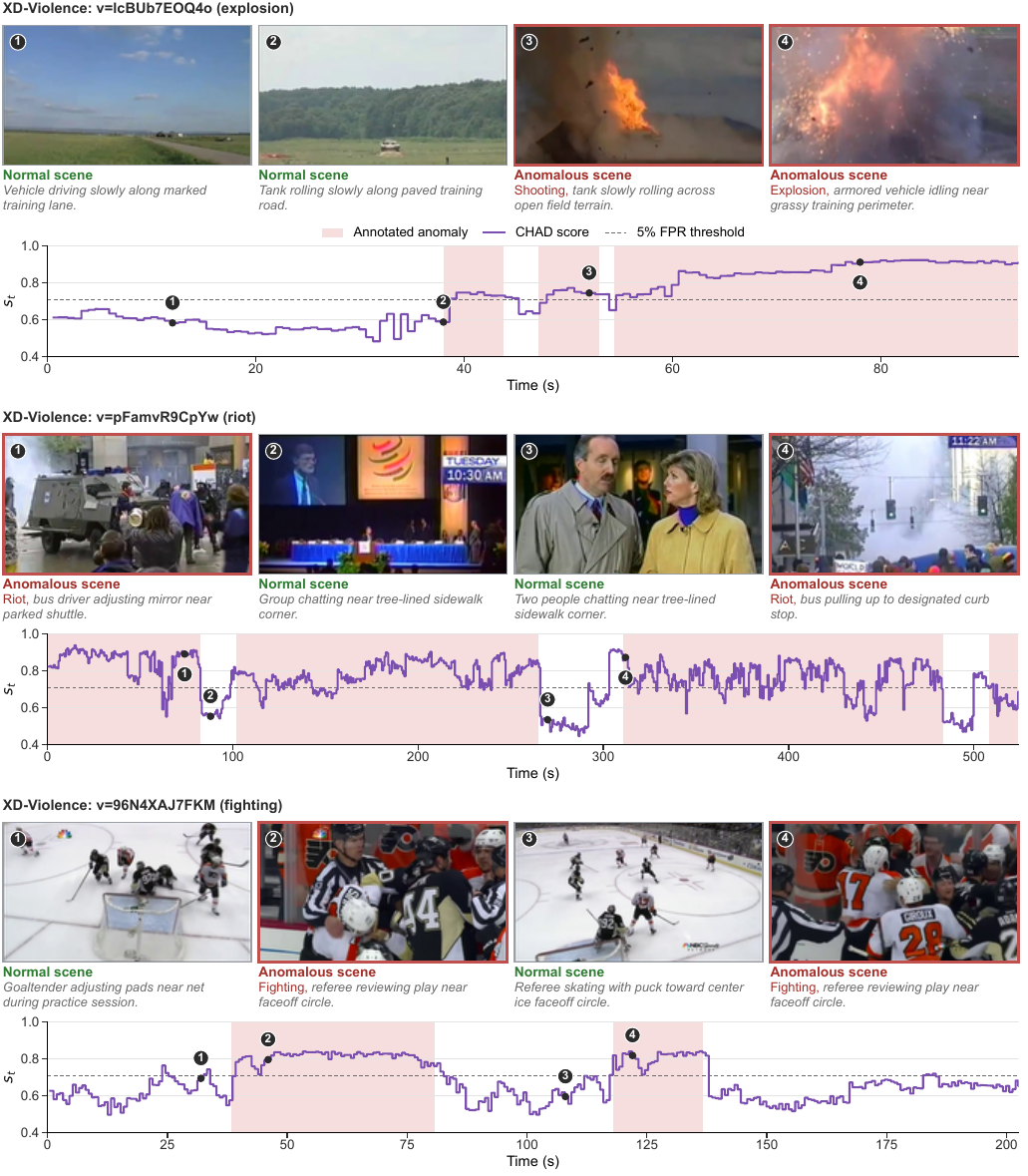}
    \caption{\textbf{Qualitative results on XD-Violence.} The curve is the score $s_t$ of \methodname, shaded regions mark the annotated anomalies, and the dashed line is the threshold at a $5\%$ false-positive rate. Below each numbered keyframe are the predicted label and the best-matching hypothesis.}
    \label{fig:qual-xd}
\end{figure*}

\Cref{fig:qual-ucf,fig:qual-xd} show five more videos in the configuration of \Cref{sec:experiments}, two from UCF-Crime and three from XD-Violence.
They follow the layout of \Cref{fig:qual-burglary079}, with the threshold at $5\%$ false-positive rate on the normal test videos.
In the following, the anomalous weight denotes the softmax weight of the anomalous hypotheses, and the sentences quoted in parentheses are the best-matching hypotheses shown below the keyframes.

\noindent\textbf{UCF-Crime.}
\texttt{Explosion033} shows a fuel station where a blast starts a fire.
Before the blast, $\psi$ already adapts the anomalous hypotheses to the scene, proposing ``\textit{road accident}'' events at the station, while $s_t$ stays below the threshold.
$s_t$ crosses the threshold at the onset of the blast.
As the fire spreads, $\psi$ proposes ``\textit{explosion}'' and ``\textit{arson}'' hypotheses, which take over the anomalous weight and keep $s_t$ above the threshold for the whole second annotated interval.
In \texttt{Robbery102}, a man attacks a woman next to a car parked in a residential driveway (``Car backing out from driveway beside fence gate'').
$s_t$ rises above the threshold as soon as the attack begins, stays above it for most of the attack, and falls back at its end.
During the attack, the best-matching hypotheses are of type ``\textit{robbery}'', the class of the video, and ``\textit{assault}''.

\noindent\textbf{XD-Violence.}
In \texttt{v=lcBUb7EOQ4o}, a tank drives across a training field (``Tank rolling slowly along paved training road'').
From the military setting, $\psi$ already proposes ``\textit{shooting}'' hypotheses, yet $s_t$ stays below the threshold while the tank only drives.
When the missile hits, $s_t$ rises above the threshold and stays above it across the three annotated intervals, as ``\textit{explosion}'' hypotheses join the bank and take over the anomalous weight.
\texttt{v=pFamvR9CpYw} is a news report that alternates riot footage with a conference room and street interviews.
$s_t$ follows the cuts: it drops when the report moves to the conference room or to the reporters, and rises again within a second each time the riot footage resumes.
In \texttt{v=96N4XAJ7FKM}, $\psi$ proposes ``\textit{fighting}'' for the hockey rink at every cycle, yet during regular play (``Goaltender adjusting pads near net during practice session'') $s_t$ stays mostly below the threshold.
When the players start fighting, the share of these hypotheses grows, and $s_t$ crosses the threshold within a second of each onset and stays above it throughout both annotated intervals.

In all five videos, $s_t$ is above the threshold within a second of every annotated onset.

\section{Limitations, Broader Impact, and Reproducibility}
\label{app:limitations}

\noindent\textbf{Limitations.}
Although \methodname advances training-free online video anomaly detection, several limitations remain.
First, we evaluate \methodname extensively on the benchmarks adopted in the literature, but we have not deployed it in a real surveillance system.
These benchmarks are curated collections of footage: they cannot represent the variability of real deployments, including different cultural contexts, privacy-preserving camera settings, and site-specific definitions of abnormality, nor do they measure how human operators act on its alerts.
Consequently, strong benchmark performance should not be interpreted as a guarantee of reliable behaviour in operational settings, and any deployment requires validation on the target site.
Second, \methodname produces anomaly scores rather than binding judgments: a high score does not establish criminality or intent, and the retrieved hypotheses do not necessarily explain the specific event.
Therefore, \methodname should be treated as a decision-support tool rather than as an autonomous decision-maker.
Finally, this work focuses on visual anomaly detection.
Some abnormal events may require additional modalities, such as audio, depth, sensor metadata, or human-provided context, to be detected reliably.
Extending \methodname to multimodal streaming evidence is an important direction for future work.

\noindent\textbf{Broader Impact.}
The primary motivation of this work is to improve open-world perception for streaming video anomaly detection.
By enabling training-free, online, and real-time scoring, \methodname may support beneficial applications such as safety monitoring in public infrastructure, industrial inspection, traffic incident detection, emergency response triage, and assistive monitoring in environments where rapid human attention is valuable.
Because \methodname does not require task-specific training on target-domain anomaly labels, it may reduce the need to collect and annotate sensitive deployment-specific video data.
Moreover, the framework can be executed locally with open-source models, reducing dependence on externally hosted APIs and helping institutions keep video data within their own infrastructure.

At the same time, video anomaly detection is a high-impact technology with the potential to be misused.
Systems that flag ``abnormal'' behaviour may be deployed in surveillance, policing, workplace monitoring, or access-control settings in ways that affect civil liberties, privacy, and freedom of movement.
False positives may disproportionately burden individuals or groups whose behaviour, appearance, or environment is underrepresented in model pretraining data or benchmark datasets.
False negatives may also create misplaced trust in automated monitoring systems.
For these reasons, \methodname should not be used as the sole basis for punitive, legal, employment, or law-enforcement decisions.
Responsible deployment requires human oversight, clear communication of system uncertainty, auditing across relevant populations and environments, and continuous monitoring for failure modes after deployment.

\noindent\textbf{Reproducibility.}
Upon publication, we will release the source code. \methodname uses open-source models and publicly available datasets, and \Cref{app:prompts} reports its prompts.

\clearpage
\input{tables/prompts}

\clearpage

%% file: tables/ablation_encoder.tex
\begin{table}[t]
\centering
\caption{\textbf{Effect of the visual encoder $\phi_{\mathrm{vid}}$.}}
\resizebox{0.99\linewidth}{!}{%
\begin{tabular}{@{}l@{\hskip 4pt}c | c@{\hskip 5pt}c c c@{}}
\toprule

\multicolumn{1}{@{}c@{\hskip 4pt}}{\multirow{2}{*}{\textbf{Encoder}}} & \multicolumn{1}{@{}c|}{\multirow{2}{*}{\textbf{Size}}} & \multicolumn{2}{c}{\textbf{XD-Violence}} & \multicolumn{2}{c@{}}{\textbf{UCF-Crime}} \\

 & & AUC (\%)$\uparrow$ & AP (\%)$\uparrow$ & AUC (\%)$\uparrow$ & AP (\%)$\uparrow$  \\
 
\midrule
\midrule

ImageBind~\cite{girdhar2023imagebind} & 1.2B & 87.10 & 73.60 & 73.54 & 18.65  \\
\rowcolor{ourcolor} Qwen3-VL-Emb.~\cite{li2026qwen3} & 2B & \underline{92.45} & \underline{80.04} & \textbf{84.45} & \textbf{38.12} \\
PerceptionEncoder~\cite{bolya2025perception} & 2B & \textbf{92.77} & \textbf{80.69} & \underline{75.34} & \underline{24.50} \\

\bottomrule

\end{tabular}%
}
\label{tab:ablation_encoder}
\end{table}

%% file: tables/prompts.tex
\tcbset{promptbox/.style={enhanced, boxrule=0.4pt, arc=1.5pt,
    colframe=black!45, colback=black!2, colbacktitle=black!10, coltitle=black,
    fonttitle=\small\bfseries, titlerule=0.4pt,
    left=5pt, right=5pt, top=4pt, bottom=4pt, toptitle=2pt, bottomtitle=2pt,
    fontupper=\footnotesize\ttfamily, before upper={\setlength{\parskip}{2pt}\raggedright}}}

\begin{table*}[!htbp]
\begin{tcolorbox}[promptbox, title={Anomaly Enumeration Prompt $P_{\text{anom}}$}]
You are analyzing a surveillance camera frame.

\textbf{Step P} --- Describe the PLACE only: the location type, its fixed layout and objects, and the kinds of people or vehicles that use it. Do not describe what anyone is doing right now, and do not mention any incident, damage, fire, smoke, weapon or injury.

\textbf{Step A} --- Describe the scene: identify the location type (e.g.\ parking lot, retail store aisle, street, corridor, gas station) and what the people visible are actively doing. Focus on actions and context.

\textbf{Step B} --- Select the anomaly types that are PLAUSIBLE given this location type and the people present (example: Abuse, Arrest, Arson, Assault, Burglary, Car Accident, Explosion, Fighting, Riot, Road Accident, Robbery, Shooting, Shoplifting, Stealing, Vandalism).
\end{tcolorbox}
\caption{\textbf{Prompt $P_{\text{anom}}$}, issued to $\psi$ with the current frame at each generation cycle. From the second cycle onwards, it is preceded by \texttt{Previously observed in this scene:} and up to three previous scene descriptions.}
\label{tab:prompt_anomaly}
\end{table*}

\begin{table*}[!htbp]
\begin{tcolorbox}[promptbox, title={Normal Hypothesis Prompt $P_{\text{norm}}$}]
\textbf{Context:} <scene>.

\medskip
\textbf{Task:} Generate <N> short captions of what this camera is likely to record in the next few seconds if the scene continues ordinarily. Each caption (8--12 words) describes a plausible next moment, not this frame: start from the people and vehicles currently visible and from the layout and objects of the place, and describe what they would ordinarily do next.

\medskip
\textbf{Requirements:}

- Present continuous tense, one clear action per caption.

- Subject + action + location element
  (e.g.\ 'Customer placing item in shopping cart near aisle end.').

- Vary subjects: single person, pair, small group, vehicle.

- Anchor to the specific location type shown (store, street, parking lot, etc.).

- Only calm, uneventful activity: no incident, conflict, damage, fire, smoke, weapons, injuries, or people on the ground.

- Must NOT describe or imply any anomaly. If the frame shows an incident, ignore it and describe how the place ordinarily continues.

\medskip
Examples for a supermarket: 'Shopper scanning items at self-checkout terminal.'
| 'Two employees restocking shelves in frozen food aisle.'
| 'Customer pushing cart toward store exit.'
\end{tcolorbox}
\caption{\textbf{Prompt $P_{\text{norm}}$}, issued to $\psi$ with the current frame at each generation cycle. \texttt{<scene>} is the scene description returned by $P_{\text{anom}}$, and \texttt{<N>} is set to five.}
\label{tab:prompt_normal}
\end{table*}